\documentclass{article}
\usepackage{preprint,times}

\usepackage{amsmath,amsfonts,bm}

\def\eqref#1{equation~\ref{#1}}

\def\1{\bm{1}}

\DeclareMathAlphabet{\mathsfit}{\encodingdefault}{\sfdefault}{m}{sl}
\SetMathAlphabet{\mathsfit}{bold}{\encodingdefault}{\sfdefault}{bx}{n}

\usepackage{graphicx}
\usepackage{float}
\usepackage{booktabs}
\usepackage{amssymb}
\usepackage{enumitem}
\usepackage{makecell}
\usepackage[ruled]{algorithm2e}
\usepackage{xcolor}
\usepackage[hidelinks]{hyperref}
\usepackage{url}

\SetAlFnt{\small}
\SetAlCapFnt{\small}
\SetAlCapNameFnt{\small}
\SetAlCapHSkip{0pt}

\title{SLoHa: A 4D Human Locomotion Dataset of Scene-constrained Large-object Handling via a Democratic Data Acquisition Solution}
\author{%
  {\large\bfseries Anran Lin$^{1,2,*}$\quad Chenghong Li$^{3,*}$\quad Yiwei Zuo$^{1,2,*}$\quad Yanxi Du$^{1}$}\\[3pt]
  {\large\bfseries Mutian Xu$^{1}$\quad Yebin Liu$^{3}$\quad Xiaoguang Han$^{1,2,\dagger}$}\\[7pt]
  $^{1}$SSE, CUHKSZ \qquad $^{2}$SLAI \qquad $^{3}$Tsinghua University\\[3pt]
  {\small $^{*}$Equal contribution.\qquad $^{\dagger}$Corresponding author.}\\[4pt]
  \textbf{Project page:} \url{https://picksh.github.io/sloha-project/}%
}
\hypersetup{
  pdftitle={SLoHa: A 4D Human Locomotion Dataset of Scene-constrained Large-object Handling via a Democratic Data Acquisition Solution},
  pdfauthor={Anran Lin, Chenghong Li, Yiwei Zuo, Yanxi Du, Mutian Xu, Yebin Liu, Xiaoguang Han}
}
\begin{document}
\maketitle

\begin{figure}[H]
  \begin{center}
  \vspace{-3mm}
  \includegraphics[width=0.96\linewidth]
  {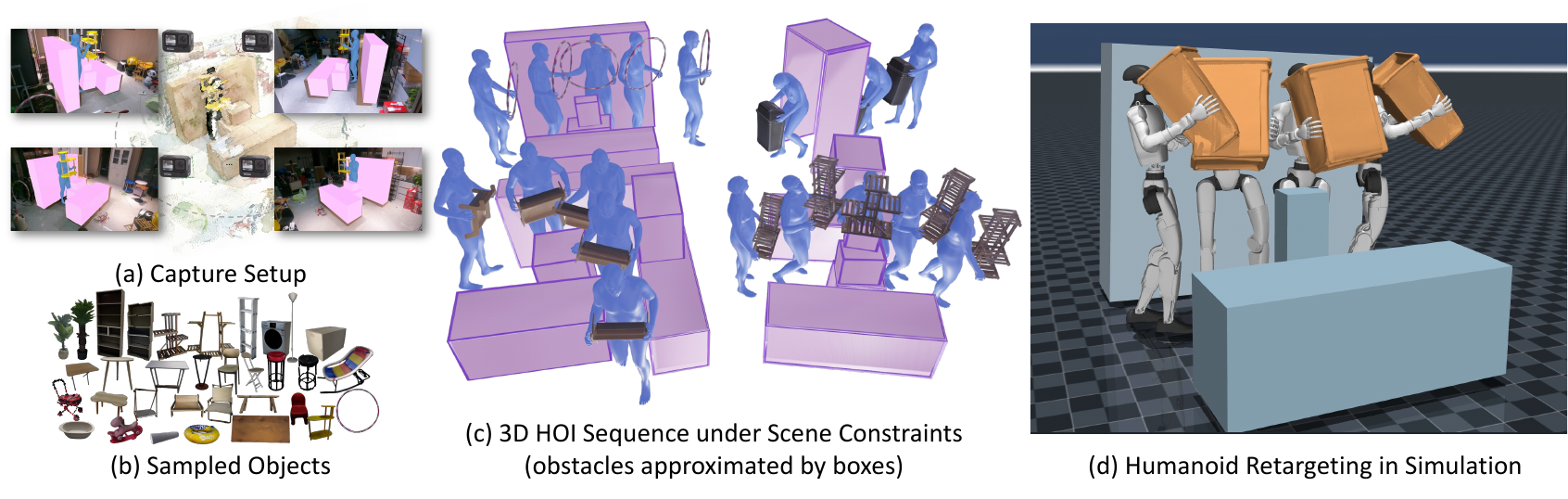}
  \end{center}
  \vspace{-4mm}
  \caption{We introduce SLoHa, the first 4D human–scene–object interaction dataset for scene-constrained large-object handling, collected with a low-cost multi-view acquisition solution. It provides reconstructed human motion (SMPL-X), scene constraints (approximated by boxes), object geometry and 6D pose sequences, covering 152 everyday large objects and diverse obstacle layouts. The collected interactions can further serve as motion references for humanoid simulation.}
  \label{fig:teaser}
\end{figure}
\vspace{-3mm}

\begin{abstract}

Carrying large objects through cluttered environments is an important capability for robots in daily assistance, logistics, and workplaces, requiring coordinated whole-body motion, object control, and obstacle avoidance. Yet learning this capability remains underexplored, partly due to the scarcity of suitable training data. Human demonstrations provide a valuable reference for robots to learn such coordinated behaviors. However, existing datasets primarily capture small-object interactions in unconstrained environments and often rely on expensive motion-capture systems that are difficult to scale, limiting the availability of scene-aware large-object demonstrations and hindering data-driven learning of this capability. To bridge this gap, we present SLoHa, a dataset for scene-constrained large-object handling, together with a democratic data acquisition solution that makes such demonstrations more accessible to collect. Using four exocentric cameras, modern reconstruction priors, and sparse human-assisted alignment, our pipeline recovers human motion, object geometry and 6D pose trajectories, and scene constraints in a shared coordinate system without specialized MoCap suits or object markers. SLoHa contains 21.4 hours of demonstrations involving 152 large objects and 435 obstacle layouts. We present a scene-conditioned large object handling benchmark. Experiments show that our dataset improves constraint-compliant motion generation, validating its effectiveness for studying scene-aware interaction and its potential use in embodied applications.
\end{abstract}

\section{Introduction}

Enabling robots to interact with objects in complex environments is essential for their deployment in daily assistance, logistics, and workplaces. Among these interactions, handling large objects (e.g., bulky boxes, large containers, and furniture) is a pivotal capability that requires coordinated whole-body motion, object control, and adaptation to surrounding obstacles. In everyday settings, transporting large objects often involves navigating narrow passages, turning corners, and avoiding surrounding obstacles. These applications motivate the study of coordinated human-object motion under scene constraints.
4D human-object interaction (HOI) data captures how people coordinate body motion and object orientation to navigate surrounding geometry, providing demonstrations for robots to learn scene-constrained large-object handling.

However, existing 4D HOI datasets predominantly focus on small-object manipulation, such as fine-grained grasping or tool usage \citep{taheri2020grab, jiang2024scaling, jiang2024autonomous}. While recent works \citep{lu2025humoto, liu2025core4d, li2023object} have begun to incorporate large objects, they are restricted to unconstrained environments with only a small number of large instances. The limited coverage of large-object interactions under scene constraints leaves a significant data gap for scene-aware HOI modeling and downstream robotic applications.

To fill this void, it is imperative to construct an HOI dataset dedicated to scene-constrained large-object handling. However, scaling up such data remains challenging. Prevailing methodologies rely heavily on specialized motion capture (MoCap) systems \citep{lu2025humoto, liu2025core4d, jiang2024autonomous}. Although capable of capturing high-quality human motion sequences, MoCap systems necessitate synchronized sensors and meticulous subject/object instrumentation. This results in high operational costs and spatial confinement, precluding data acquisition in those natural, cluttered environments that are essential for learning scene-constrained interaction strategies.  Building on these observations, our goal is to capture human interactions with large objects under scene constraints using a low-cost and easily deployable capture system.

To democratize data acquisition, we advocate for a deliberate trade-off: minimizing hardware complexity and human effort while leveraging modern algorithmic priors.
Effectively, we shift the burden from expensive hardware and labor-intensive processes to advanced algorithms. Specifically, we leverage recent breakthroughs in 3D reconstruction, such as VGGT \citep{wang2025vggt} and ReconViaGen \citep{chang2025reconviagen} for feed-forward multi-view reconstruction, FoundationPose \citep{wen2024foundationpose} for model-based tracking, and SMPLX \citep{pavlakos2019expressive} for full-body human fitting. Additionally, we incorporate a human-in-the-loop alignment module that uses sparse annotations to correct visible pose misalignment; the proportion of sequences requiring manual annotation and the alignment annotation time are reported as part of the acquisition cost.
This allows us to recover globally coherent 3D \textit{human-object-scene} information from a lightweight, sparse multi-view setup, entirely eliminating the need for specialized MoCap hardware, object markers~\citep{liu2025core4d}, or manual CAD modeling~\citep{lu2025humoto}. Through this democratic solution, we reconstruct the human body, object geometry, and static scene into a coherent coordinate system. In total, our pipeline has enabled the scalable collection of 21.4 hours of human demonstrations in structured real environments, encompassing 435 corridor-like pathway obstacle layouts and 152 everyday large objects spanning diverse categories, shapes, and volumes.

Cardboard boxes let us reconfigure real obstacles and control the clearances that shape large-object transportation. Changing their positions and heights creates narrow passages, corners, and overhead barriers with a common geometric representation. The obstacles are physically present during capture, so participants respond by changing their posture, steps, and the orientation of the load. This design records the scene geometry together with the coordinated actions it elicits. Those paired signals provide supervision for generating carrying motions that adapt to a specified passage.

To assess the utility of the collected data, we organize the evaluation around a central question: \emph{can SLoHa support learning scene-aware large-object handling?}
First, we establish a scene-conditioned HOI generation benchmark by augmenting a diffusion-based baseline with explicit scene information from SLoHa. Comparison with an otherwise matched no-scene baseline isolates the contribution of scene conditioning to adherence to environmental constraints. Second, we test whether the model adapts to new obstacle arrangements in different rooms. Finally, as a complementary robot-level evaluation, we retarget human-object interaction sequences from SLoHa to a humanoid robot and evaluate their execution in physics simulation. We additionally present real-world demonstrations on a Unitree G1 humanoid.

In summary, our main contributions are:
\begin{itemize}
[itemsep=2pt,topsep=2pt,parsep=0pt, leftmargin=2em]
   \item We construct a new 4D human-scene-object interaction dataset that is, to the best of our knowledge, the first dataset focusing on large-object handling under real-world scene constraints.
    \item We propose a democratic solution based on a lightweight real-capture setup and algorithmic data processing,
    that supports scalable, parallel acquisition of 4D human-object-scene interaction data.

    \item We conduct comprehensive experiments on scene-aware large-object interaction synthesis and physics-based humanoid retargeting for HOI simulation, empirically validating our dataset's ability to support these complex tasks.
\end{itemize}

\begin{table}[tbp]
\caption{Comparison of human-object and human-scene interaction datasets.}
\vspace{-4mm}
\label{tab:dataset_comparison}
\begin{center}
\resizebox{\columnwidth}{!}{
\begin{tabular}{lcccccc}
\toprule
Name & Hours & \makecell[c]{Specialized\\MoCap Hardware} &\makecell[c]{Scene\\ Constraint } & \makecell[c]{Dynamic\\ Object} & \makecell[c]{Environment /\\layout count} & \#Obj \\
\midrule
PROX~\citep{hassan2019resolving} & 0.9 & $\times$ & \checkmark & $\times$ & 12 & -  \\
GRAB~\citep{taheri2020grab} & 3.8 & \checkmark & $\times$ & \checkmark & - & 51  \\
BEHAVE~\citep{bhatnagar2022behave} & 4.2 & $\times$ & $\times$ & \checkmark & - & 20 \\
NeuralDome~\citep{zhang2023neuraldome} & 4.6 & \checkmark & $\times$ & \checkmark & - & 23 \\
Circle~\citep{araujo2023circle} & 10.0 & \checkmark & \checkmark & $\times$ & 9 & - \\
OMOMO~\citep{li2023object} & 10.0 & \checkmark & $\times$ & \checkmark & - & 15  \\
TRUMANS~\citep{jiang2024scaling} & 15.0 & \checkmark & \checkmark & \checkmark & 100 & 20  \\
LINGO~\citep{jiang2024autonomous} & 16.0 & \checkmark & \checkmark & \checkmark & 120 & 20 \\
ParaHome~\citep{kim2025parahome} & 8.1 & \checkmark & \checkmark & \checkmark & 1 & 22  \\
Core4D-Real~\citep{liu2025core4d} & 2.8 & \checkmark & $\times$ & \checkmark & - & 37  \\
HUMOTO~\citep{lu2025humoto} & 2.2 & \checkmark & $\times$ & \checkmark & - & 63  \\
\midrule
\textbf{Ours} & \textbf{21.4} & \textbf{$\times$} & \checkmark & \checkmark & \makecell[c]{\textbf{435 obstacle layouts}\\(2 rooms)} & \textbf{152}  \\
\bottomrule
\end{tabular}
}
\vspace{-4mm}
\end{center}
\end{table}

\section{Related Work}
\textbf{Human Motion Datasets.} The early exploration of human motion modeling has contributed to the development of several high-resolution optical motion capture datasets such as CMU~\citep{cmu_mocap} and Human3.6M~\citep{ionescu2013human3}.  However, the scale of these datasets remains limited due to the complexity and high cost of the data acquisition systems. To address this issue, AMASS~\citep{mahmood2019amass} unified multiple previous motion capture datasets based on optimization algorithms, which has inspired the scaling up of later human motion data collection~\citep{cai2022humman, xiong2024mvhumannet}.  As generative models~\citep{kingma2013auto, ho2020denoising} witness rapid progress, researchers are delving into human motion synthesis. Text-to-motion is one of the most attractive topics in conditional motion generation, where motions are generated based on textual descriptions. The text-aligned motion generation task benefits from the BABEL~\citep{punnakkal2021babel} and HumanML3D~\citep{guo2022generating} datasets, which contribute language labels to the existing marker-based mocap data through crowdsourced data collection. Follow-up works Motion-X~\citep{lin2023motion} and Go-to-Zero~\citep{fan2025go} collect human motion data from web-scale video sources, and to facilitate dataset scaling, these works leverage pretrained SMPLX estimation models and optimize global motion to guarantee dataset quality. Additionally, HUMANISE~\citep{wang2022humanise} and TeSMo~\citep{yi2024generating} collect human motion data in various 3D scenes with text annotations for text-controlled, scene-aware motion generation. These works align the captured human motion sequences from AMASS and HumanML3D with the existing scanned~\citep{dai2017scannet} or synthetic~\citep{fu20213d} indoor scenes. However, these works only consider human activities within static surroundings, thus overlooking broader interactive engagements with dynamic objects.

\noindent\textbf{Human-object Interaction Datasets}. This line of work collects both human motion and object motion. GRAB~\citep{taheri2020grab} is the first datasets that addresses the full-body human-object interaction.
BEHAVE~\citep{bhatnagar2022behave} and OMOMO~\citep{li2023object} present the complex daily human-object contact scenarios and record interactions with larger-sized objects. However, the limited data for each object impedes the model’s capacity to generalize to unseen object categories. Subsequent works, such as IMHD$^2$~\citep{zhao2024m}, focus specifically on highly dynamic human-object interactions involving sports activities. ParaHome~\citep{kim2025parahome} designs a sophisticated home capture system with 3D ArUco markers to capture dynamic 3D movements of humans and objects within a typical home environment. HUMOTO~\citep{lu2025humoto} captures human-object interaction sequences involving multiple objects, with a specific focus on detailed hand poses. More recent efforts target the more complex scenario of human-object-human interaction in real-world settings.  Core4D~\citep{liu2025core4d} and InterVLA~\citep{xu2025perceiving} both use a hybrid RGB-Mocap system composed of two egocentric RGB cameras, four or five exocentric RGB cameras, and an OptiTrack MoCap system. Despite these hybrid designs, current frameworks still rely on costly optical motion capture components, alongside additional industrial reconstruction or artist-crafted object geometries. This reliance impedes the scalability of human-object interaction datasets. Moreover, these works also fail to take scene constraints into account in their data collection process. We argue that modeling large object manipulation necessitates considering scene constraints.  In this work, we aim to propose a low-cost solution for capturing human-object interactions to expand dataset scale while incorporating scene constraints.

\noindent\textbf{Human-scene-object interaction.} Humans naturally interact with both objects and surrounding environments, engaging in various social activities. However, the acquisition and alignment of human, object, and corresponding scene geometries are highly challenging, which results in a scarcity of relevant data. Existing human–scene–object datasets attempt to fill this gap but still suffer from inherent limitations. HOI-M3~\citep{zhang2024hoi} dataset captures human–object interactions within a contextual environment, with a focus on scenarios involving multiple humans and objects. However, this work treats the scene as a set of discrete objects rather than an integrated environment. TRUMANS~\citep{jiang2024scaling} and LINGO~\citep{jiang2024autonomous} explore the collection of human–object interaction data integrated with indoor scene geometry via a VICON motion capture system. However, the object inventory within these datasets is restricted to small-scale items. SLoHa focuses on single-person large-object transportation through modular passage constraints, with reconstructed human motion, object geometry and trajectories, and obstacle geometry in a shared coordinate system. Our contribution lies in the task-focused coverage and acquisition pipeline of SLoHa, complementing these existing resources.

\section{Dataset Construction}
\label{sec:dataset_construction}
\begin{figure}[t]
  \begin{center}
  \includegraphics[width=0.96\linewidth]
  {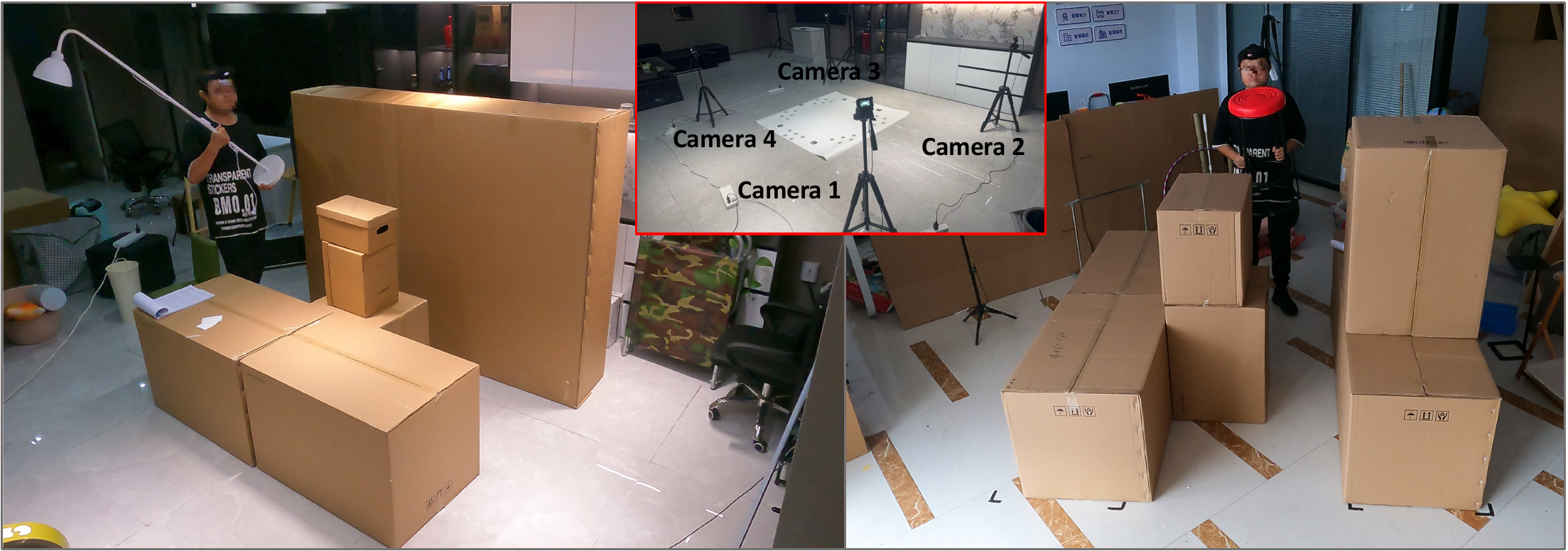}
  \vspace{-4mm}
  \end{center}
  \caption{\textbf{Capture setup.} Four exocentric GoPro cameras record large-object handling in modular obstacle layouts. The cameras cost approximately \$1500 USD in total.}
  \vspace{-3mm}
  \label{fig:setup}
\end{figure}

SLoHa captures scene-constrained large-object handling with an accessible multi-view system; Table~\ref{tab:dataset_comparison} compares its coverage with existing datasets.

\subsection{Data Capture}
The capture design combines inexpensive cameras with modular physical obstacles. Four static viewpoints provide complementary observations of the subject and the carried object, which may occlude one another during transportation. Rather than prescribing a detailed motion trajectory, we vary the object and the surrounding passage so that the demonstrations contain human responses to different spatial constraints. The same acquisition procedure can be deployed in separate rooms without instrumenting the subjects or attaching markers to each object.

We record synchronized 4K videos at 30 FPS over an area of approximately $10\text{m}^2$ (Fig.~\ref{fig:setup}). Reconstruction uses four exocentric GoPro cameras; an additional head-mounted view is recorded but not used. Subjects naturally transport designated objects through obstacle layouts under task-level instructions specifying the goal and collision-avoidance requirements. We recruit two subjects per room configuration, provide approximately one day of familiarization, and collect data over roughly three months using two systems in two rooms.

\begin{figure}[t]
  \begin{center}
  \includegraphics[width=0.96\linewidth]
  {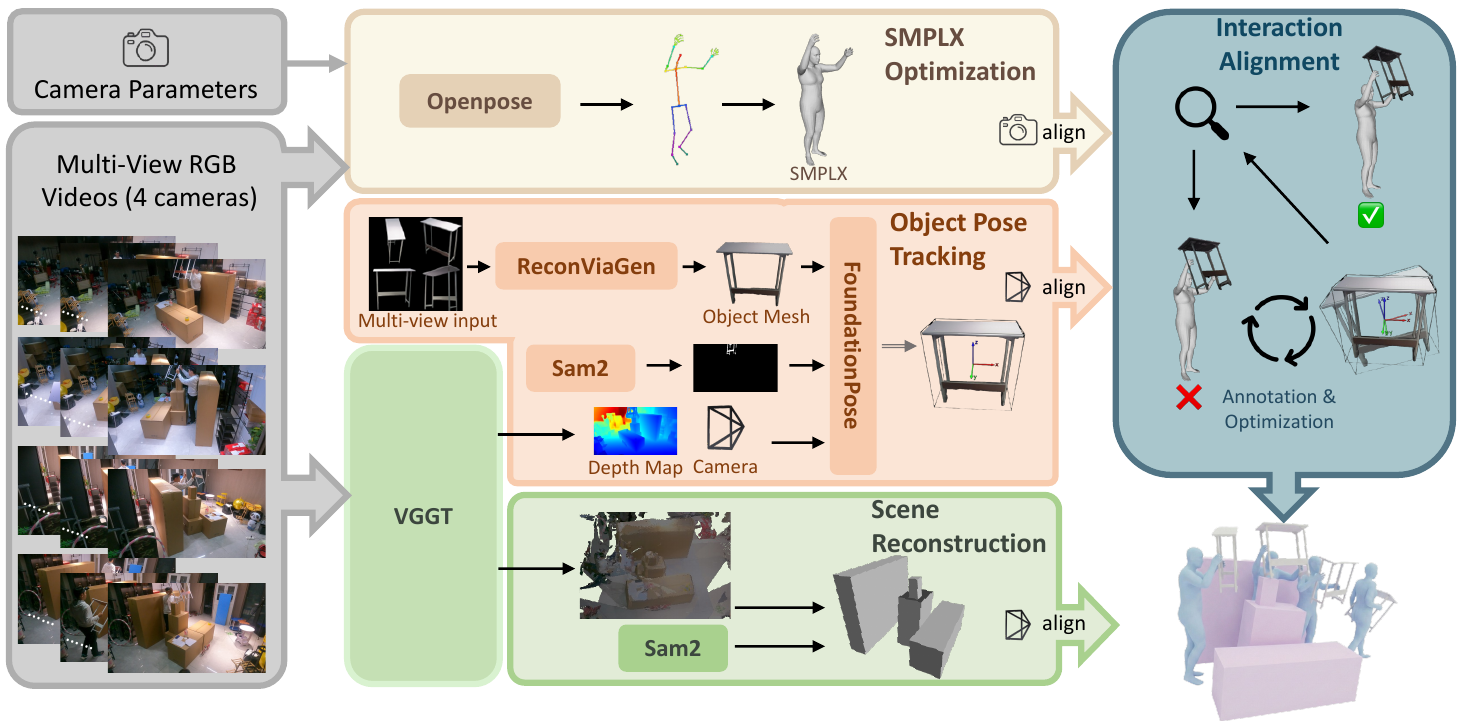}
  \vspace{-5mm}
  \end{center}
  \caption{\textbf{Processing pipeline.} Multi-view videos yield aligned scene geometry, human motion, and object poses, followed by human-assisted interaction alignment.}
  \label{fig:pipeline}
  \vspace{-4mm}
\end{figure}

\subsection{4D Data Reconstruction}
Our pipeline (Fig.~\ref{fig:pipeline}) reconstructs the scene, SMPL-X human motion, and object geometry and 6D trajectories in a shared coordinate system.

The output separates static surroundings from the two moving components of the interaction. Scene geometry describes the available space, the human representation describes whole-body locomotion, and the object mesh and pose sequence describe the volume swept by the carried object. Aligning these components is necessary because a plausible human trajectory alone does not determine whether a large object can pass through the same space. This representation supports joint human--object modeling and the scene-penetration evaluations below.

\textbf{Scene reconstruction.} VGGT~\citep{wang2025vggt} provides camera poses, depth maps, and point maps. We represent obstacles with enclosing 3D bounding boxes in the shared scene frame. This representation directly specifies the occupied volumes that the body and carried load must clear.

The bounding-box representation matches the modular capture setup and retains the dimensions most directly relevant to transportation: corridor width, obstacle height, and the clearance available for turning or lifting an object. This shared occupancy representation lets the generation model use the same kind of geometric input across layouts while learning distinct movements for narrow passages, corners, and overhead obstacles.

\textbf{SMPLX optimization.} Following~\citet{xiong2024mvhumannet,li2025mvhumannet++}, we triangulate multi-view OpenPose keypoints~\citep{cao2017realtime}, fit per-frame SMPL-X body pose and shape using EasyMocap~\citep{easymocap} under multi-view keypoint constraints, and refine poses with a learned body prior to suppress implausible joint configurations.

The calibrated views constrain the same body estimate from complementary directions, while the parametric representation provides a common format across subjects and sequences. We retain the fitted whole-body motion alongside the independently estimated object trajectory, allowing downstream models to study their coordination rather than infer object motion from the body alone.

\textbf{Object pose tracking.} ReconViaGen~\citep{chang2025reconviagen} reconstructs reusable object meshes from surrounding videos. SAM2~\citep{ravi2024sam2} tracks object masks across frames. We align the reconstructed mesh with the scene-derived object point cloud to resolve their relative scale, then use FoundationPose~\citep{wen2024foundationpose} to estimate 6D poses from the mesh, masks, depth maps, and camera parameters.

A short surrounding video produces a reusable mesh for each object, which can serve multiple recordings. Mask tracking maintains the association with that object over the sequence, and the estimated rotations and translations place its geometry in the shared scene frame. Sparse multi-view correspondences then initialize refinement of visibly misaligned poses.

\subsection{Interaction Alignment}
We correct visible object-pose misalignment in two stages. First, sparse 2D correspondences across camera views initialize the object pose in 3D. Second, hand--object correspondences refine the pose while regularization keeps it close to the network prediction. This human-assisted procedure improves geometric consistency without dense annotation.

Annotators mark corresponding object points in a reference frame rather than edit a complete 3D trajectory. The refined reference pose initializes subsequent frames; the second stage balances interaction consistency against the original pose estimate. This keeps human input sparse while retaining an explicit mechanism for correcting visible reconstruction errors.

\begin{figure}[t]
  \begin{center}
  \includegraphics[width=0.96\linewidth]{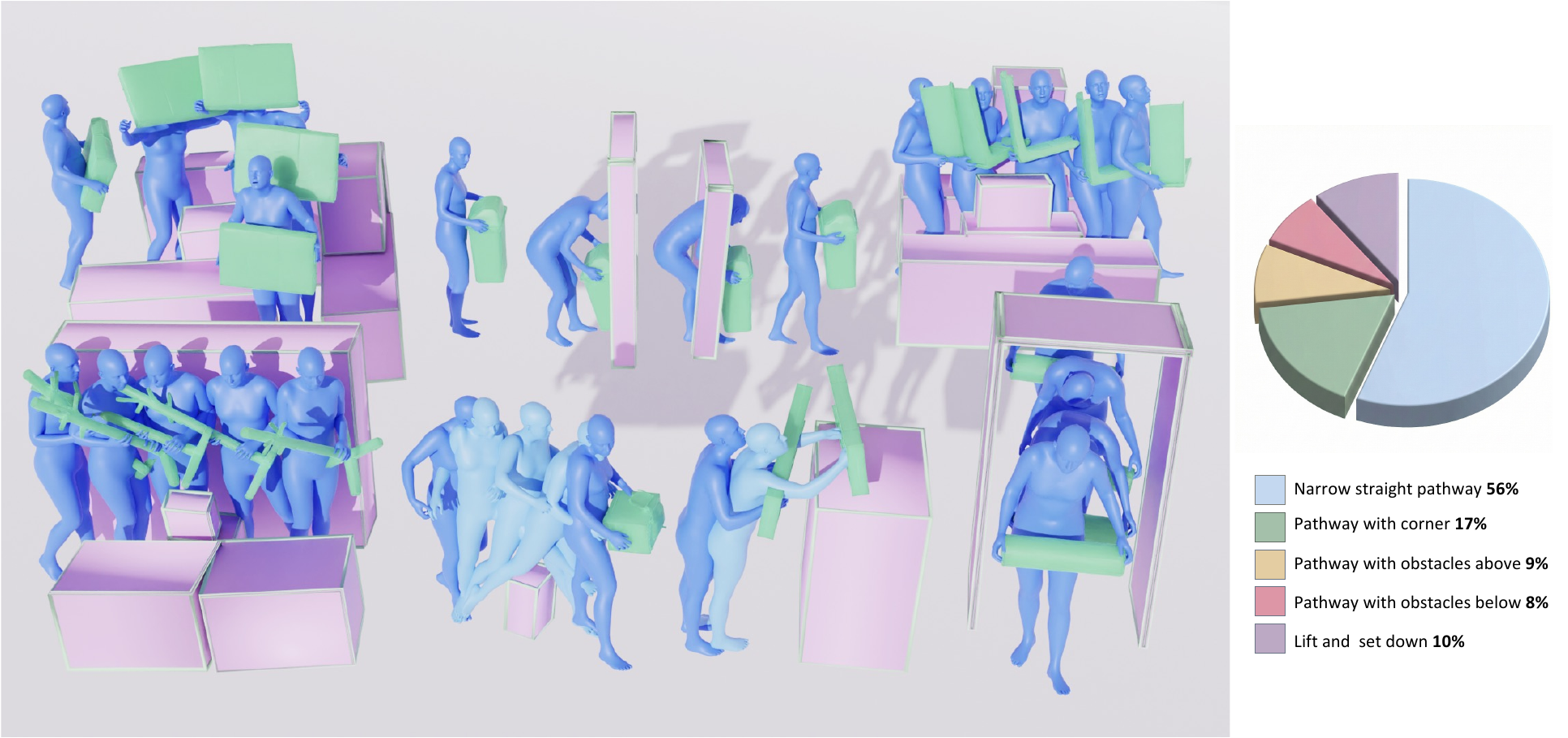}
  \vspace{-3mm}
  \end{center}
  \caption{\textbf{Dataset gallery and distribution.} Left: interactions across the five scene-layout types. Right: their distribution in SLoHa.}
  \label{fig:dataset_gallery}
  \vspace{-3mm}
\end{figure}

\begin{figure}[t]
  \begin{center}
  \includegraphics[width=0.96\linewidth]
  {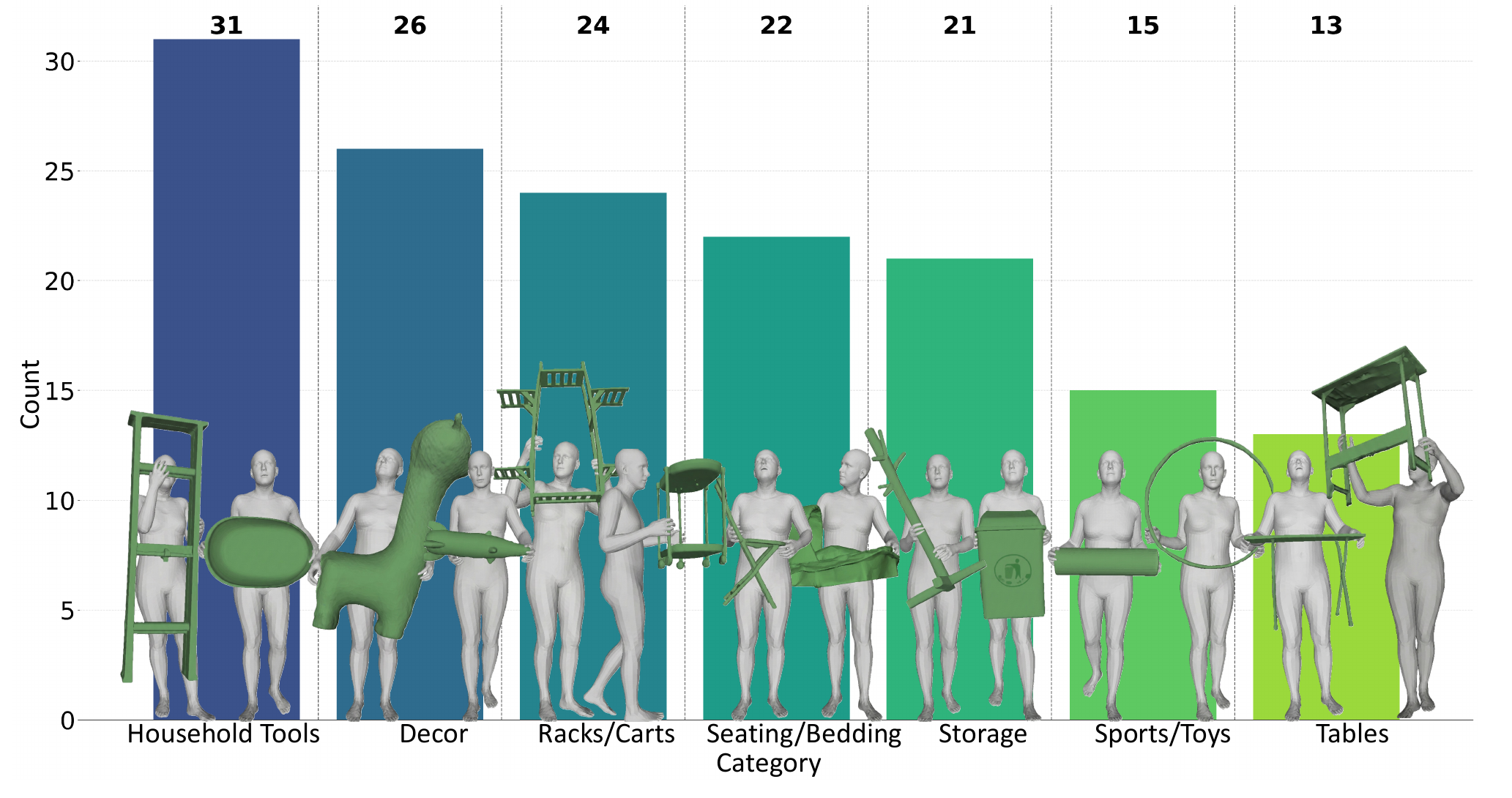}
  \vspace{-5mm}
  \end{center}
  \caption{\textbf{Object distribution and examples.} The 152 large objects span seven functional categories and diverse geometries.}
  \vspace{-3mm}
  \label{fig:stat1}
\end{figure}

\subsection{Statistics}
\textbf{Object categories.} SLoHa contains 152 objects across seven functional categories: Sports/Toys, Storage, Tables, Seating/Bedding, Household Tools, Racks/Carts, and Decor (Fig.~\ref{fig:stat1}). Selected for two-handed carrying, their elongated, wide, tall, and irregular shapes encourage varied grasp placement, torso stabilization, and motion strategies.

\textbf{Scene layouts.} The 435 layouts cover straight passages, corners, overhead obstacles, ground-level obstacles, and lift-and-set-down scenarios (Fig.~\ref{fig:dataset_gallery}), eliciting diverse whole-body and object-motion adaptations.
These variations complement object diversity: the same transport goal may require different strategies depending on both the object's extent and the surrounding free space.

\textbf{Motion Quality.} Table~\ref{tab:data_quality} reports motion metrics following~\citet{lu2025humoto}. SLoHa achieves the lowest foot sliding and object jerk among the compared datasets, while retaining a diversity score close to OMOMO.

\begin{table}[t]
\caption{Motion-quality comparison. }
\label{tab:data_quality}
\begin{center}
\begingroup
\small
\setlength{\tabcolsep}{4pt}
\begin{tabular}{lcccccc}
\toprule
Dataset & \multicolumn{5}{c}{Human motion} & Object motion \\
\cmidrule(lr){2-6}\cmidrule(lr){7-7}
 & \makecell{Foot sliding\\(cm) $\downarrow$}
 & \makecell{Jerk\\(m/s$^3$) $\downarrow$}
 & \makecell{MSNR\\(dB)}
 & \makecell{Coherence\\ $\uparrow$}
 & \makecell{Diversity\\ $\uparrow$}
 & \makecell{Jerk\\(m/s$^3$) $\downarrow$} \\
\midrule
OMOMO\citep{li2023object} & 2.130 & 15.10 & 12.37 & 0.619 & \textbf{0.978} & 27.40 \\
HUMOTO\citep{lu2025humoto} & 0.958 & \textbf{1.87} & 9.42 & \textbf{0.653} & 0.956 & 1.13 \\
SLoHa(Ours) & \textbf{0.658} & 4.33 & 21.92 & 0.522 & 0.971 & \textbf{0.76} \\
\bottomrule
\end{tabular}
\endgroup
\end{center}
\end{table}

\textbf{Acquisition cost.} Four GoPro cameras cost approximately \$1500 USD. About 30\% of sequences require alignment annotation, averaging 30 seconds per corrected sequence.

\begin{table}[t]
\caption{Quantitative results of locomotion through straight corridors.}
\vspace{-4mm}
\label{tab:scene_condition}
\begin{center}
\resizebox{\columnwidth}{!}{
\begin{tabular}{lcccccc}
\toprule
& \multicolumn{3}{c}{Human} & \multicolumn{3}{c}{Object} \\
\cmidrule(lr){2-4} \cmidrule(lr){5-7}
\textbf{Conditioning} & $Pene_{\%scene}\downarrow$ & $Pene_{mean}\downarrow$ & $Pene_{max}\downarrow$ & $Pene_{\%scene}\downarrow$ & $Pene_{mean}\downarrow$ & $Pene_{max}\downarrow$ \\
\midrule
w/o scene cond. & 16\% & 1.26 & 7.55 & 27\% & 24.63 & 158.98  \\
w/ scene cond.  & \textbf{13\%} & \textbf{0.78} & \textbf{4.69} & \textbf{18\%} & \textbf{12.64} & \textbf{72.23} \\
\bottomrule
\end{tabular}
}
\vspace{-5mm}
\end{center}
\end{table}

\section{Downstream Evaluation}
\label{sec:downstream_evaluation}
Our experiments follow the demonstrations from generation to execution. The generation benchmark measures how scene occupancy improves carrying motions; obstacle replacement tests whether those motions adapt to new openings; and humanoid experiments test whether the captured references support tracking and physical transport. We evaluate generated motion using human and object clearance and evaluate execution through simulator rollouts and hardware demonstrations.
\subsection{Scene-constraint Locomotion Synthesis}
\label{subsec: scene-constraint}
This task tests whether a model can use SLoHa demonstrations to adapt large-object carrying motions to surrounding obstacles. The body and the carried object sweep out different volumes, so both must clear the passage. The model coordinates locomotion and object orientation along a desired route, including local adjustments for constrained passages and turns.
We generate human--object trajectories $(H,O)$ from the initial human state $h_0$, object pose $o_0$, object mesh $M$, instruction $T$, sparse waypoints $W$, and scene occupancy $S$:
$$
p_\theta(H,O \mid h_0, o_0, M, W, S, T).
$$
Waypoints guide the route while leaving local body and object adjustments to the model.
Here, $H$ is the sequence of human poses and $O$ the corresponding sequence of object rotations and translations. The object mesh specifies the carried geometry, while scene occupancy specifies the surrounding barriers. Between successive waypoints, the model determines how the body turns, steps, and repositions the load in response to the available clearance.

\textbf{Baselines.} Both settings use the same CHOIS~\citep{li2024controllable} backbone, SLoHa motions, and data split. \textbf{Without Scene Condition} omits scene geometry; \textbf{With Scene Condition} additionally receives reconstructed occupancy. This comparison isolates the contribution of scene input.
CHOIS jointly generates human and object motion with a conditional diffusion model. Both settings receive the same initial states, carried-object geometry, instruction, and waypoint guidance. In the scene-conditioned model, an occupancy encoder provides local information about the barriers along the route. The shared task inputs let us measure the contribution of that geometric signal.
We use a 90\%/10\% train/test split with no overlap in obstacle layouts. Clips from the same recording stay together.

\textbf{Metrics.} Following DIMOS~\citep{zhao2023synthesizing}, we separately measure human and object penetration: the proportion of vertices intersecting the scene ($\text{Pene}_{\%\text{scene}}$), mean penetration score ($\text{Pene}_{\text{mean}}$), and maximum score ($\text{Pene}_{\text{max}}$).
The intersection ratio measures the extent of overlap, the mean captures typical penetration, and the maximum highlights severe collisions. We report human and object scores separately because a turn can improve body clearance while increasing the space swept by the load. Lower values indicate better geometric compliance with the specified route and obstacles.

\textbf{Result.} Scene conditioning reduces all reported human and object penetration metrics (Table~\ref{tab:scene_condition}).
For the carried object, mean penetration decreases from 24.63 to 12.64 and maximum penetration from 158.98 to 72.23. Human mean penetration also decreases from 1.26 to 0.78.

\begin{figure}[!t]
  \vspace{3mm}
  \begin{center}
  \includegraphics[width=0.88\linewidth]{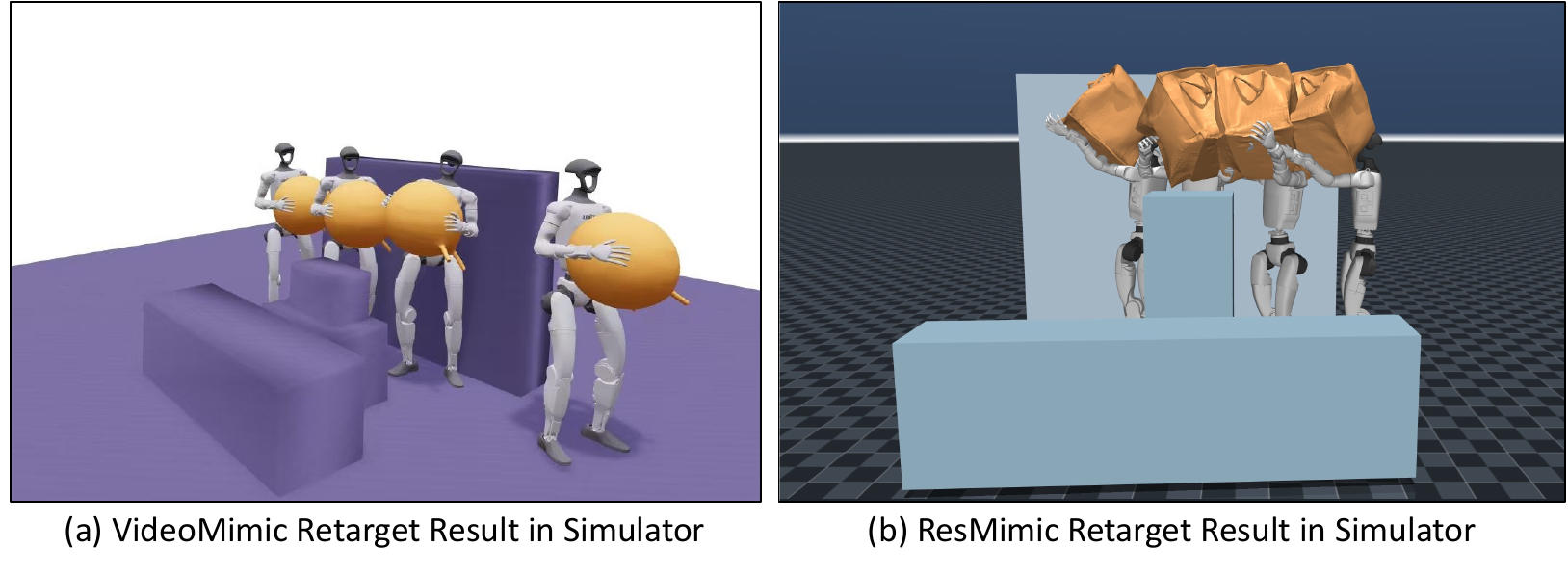}
  \vspace{-6mm}
  \end{center}
  \caption{Humanoid simulation results using SLoHa demonstrations. (a) VideoMimic retargeting and reference-motion tracking in simulation. (b) OmniRetarget--ResMimic retargeting and physics-based object carrying in simulation.}
  \label{fig:simulator}
  \vspace{-4mm}
\end{figure}

\subsection{Humanoid Simulation and Real-Robot Execution}
\label{sec:sim_scope}
To assess SLoHa's utility for humanoid applications, we use two retargeting and control pipelines to demonstrate that its reconstructed motions can be transferred to a humanoid and executed in simulation. With VideoMimic~\citep{allshire2025visual}, we retarget SMPL-X motions to G1 and fine-tune the scene-conditioned tracking policy on SLoHa motions and scenes, improving aggregate tracking success from 4.88\% to 93.20\%. In the second pipeline, we first use OmniRetarget~\citep{yang2025omniretarget} to retarget SMPL-X motions to G1, then use the retargeted motions as references to train a control policy with ResMimic~\citep{zhao2025resmimic} in the simulator. Figure~\ref{fig:simulator}(a,b) shows representative results from the two pipelines.

\begin{figure}[htbp]
  \centering
  \includegraphics[width=\linewidth]{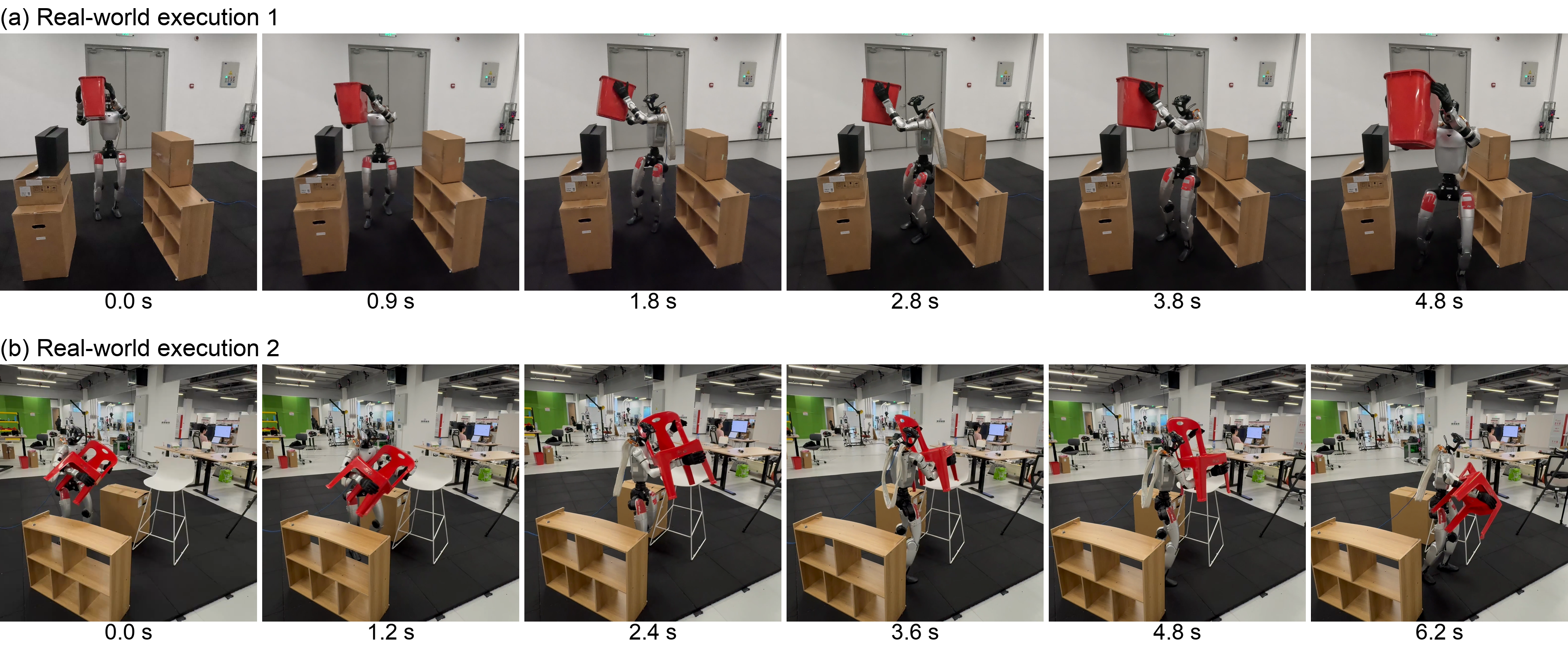}
  \caption{\textbf{Real-world execution on a Unitree G1.} The robot carries (a) a bin and (b) a chair. Each row shows six frames in chronological order, with timestamps relative to the start of the recording.}
  \label{fig:real_world_g1}
\end{figure}

\textbf{Real-robot execution.} We deployed two ResMimic policies trained in simulation on a physical Unitree G1. Figure~\ref{fig:real_world_g1} shows how the robot coordinates its steps with the orientation of the load in each trial. In (a), the robot turns while carrying a bin through a narrow passage. In (b), it tilts and raises a chair to maneuver it between pieces of furniture. Both policies use motion references retargeted from SLoHa demonstrations.

\subsection{In-the-Wild Obstacle Replacement}
\label{sec:obstacle_replacement}
The modular capture setup lets us vary clearance systematically. We test transfer by keeping the transport task fixed and changing the obstacle shapes and positions that govern how the person and the load can pass.

\begin{figure}[H]
  \centering
  \includegraphics[width=0.9\linewidth]{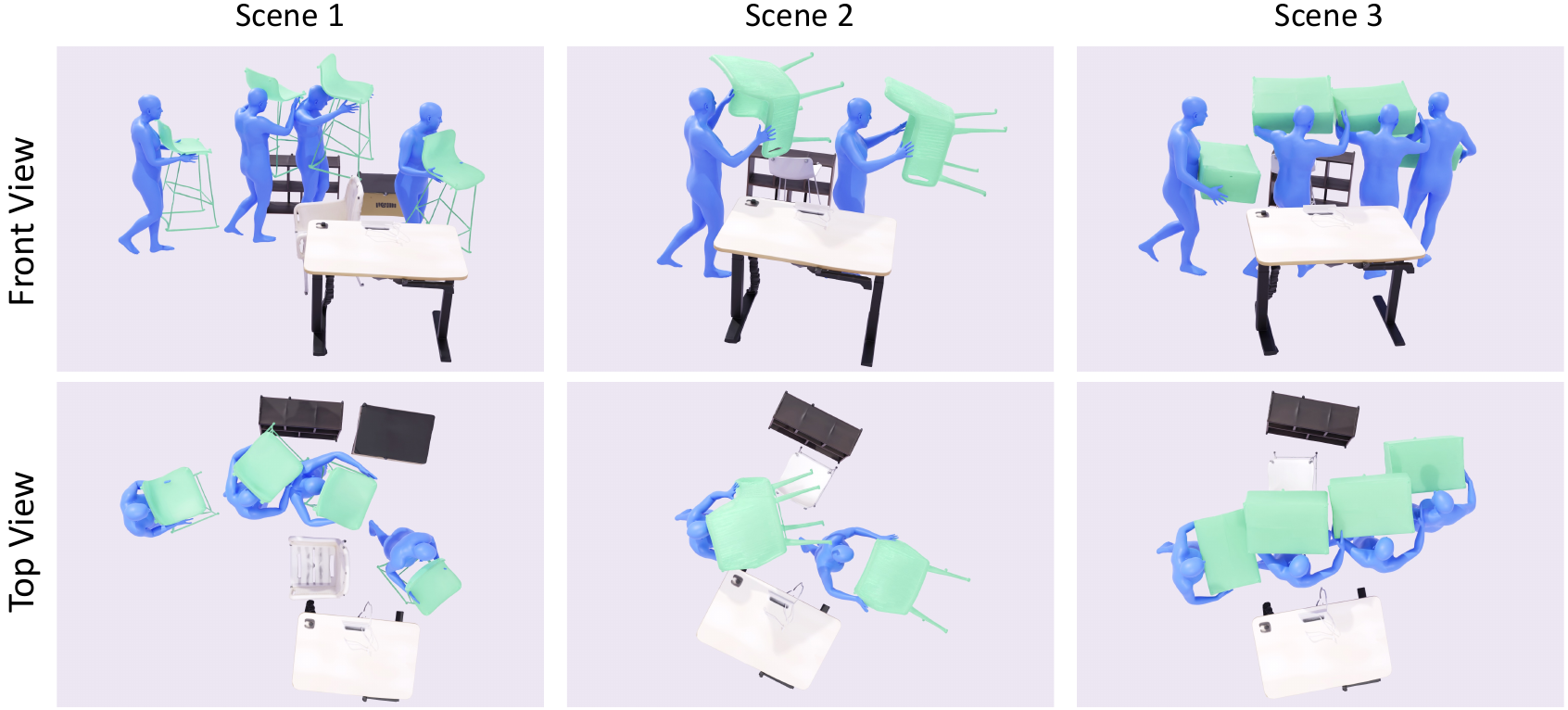}
  \caption{In-the-wild carrying motion in different rooms with real objects as obstacles.}
  \label{fig:realobj}
\end{figure}

We apply the same SLoHa-trained CHOIS model from Sec.~\ref{subsec: scene-constraint} in different physical rooms, replacing the modular boxes with real objects. The model uses reconstructed obstacle occupancy to account for the clearance available to the body and load. Figure~\ref{fig:realobj} shows the resulting motions in the new arrangements.

The body changes its path and the load reorients to clear the opening. These examples suggest that demonstrations collected with simple physical barriers can transfer beyond the original box layouts.

The recorded motions show how these adjustments vary across layouts. With the person and object held fixed, the median cross-layout differences are $9.4^\circ$ in pelvis turning amplitude and 29.5~cm in the load's vertical excursion. Its median height also differs by 12.2~cm, showing how both body turning and load placement vary with the obstacle geometry.
The excursion describes how far the load moves up and down within a recording; the median height describes where the load is typically held. The summary weights each object equally.

We also compare two scene-conditioned CHOIS models on shared held-out layouts and objects. In the bar-stool task, the SLoHa-trained model turns and reorients the load to clear the opening. The model trained on HUMOTO with post-hoc cuboids takes a straighter path and the stool intersects an obstacle. Physical capture provides demonstrations of the coordinated response that adding cuboids to an existing trajectory leaves unchanged.

\sloppy
\section{Limitation and Conclusion}
We present SLoHa, a 4D HOI dataset of scene-constrained large-object handling, together with a democratic acquisition solution based on sparse multi-view videos and human-assisted reconstruction. Motivated by robotic transportation tasks, the dataset records the coupled human, object, and scene information needed to study obstacle-aware interactions. The scene-conditioned generation benchmark demonstrates improved geometric compliance. We also demonstrate two carrying behaviors on a physical Unitree G1 using policies trained in simulation on SLoHa motion references.
Since our current scenes are mainly corridor-style layouts, our reconstruction/obstacle representations may miss fine details under heavy occlusion, especially contact details. Future work will expand to more diverse environments and interactions, improve reconstruction fidelity and contact modeling, and extend closed-loop deployment to more diverse real-world settings.

\setlength{\bibsep}{3.5pt plus 0.5pt minus 0.5pt}
\bibliography{reference}
\bibliographystyle{iclr2027_conference}

\end{document}